\pdfoutput=1
\PassOptionsToPackage{table}{xcolor} %
\documentclass{article}

\usepackage{microtype}
\usepackage{graphicx}
\usepackage{booktabs}
\usepackage{hyperref}
\usepackage{xurl} %

\expandafter\def\csname ver@algorithmic.sty\endcsname{}
\usepackage[preprint]{icml2027}

\usepackage{amsmath,amsfonts,bm}

\def\eqref#1{equation~\ref{#1}}

\def\1{\bm{1}}

\DeclareMathAlphabet{\mathsfit}{\encodingdefault}{\sfdefault}{m}{sl}
\SetMathAlphabet{\mathsfit}{bold}{\encodingdefault}{\sfdefault}{bx}{n}

\usepackage{xspace}
\usepackage{amsmath,amssymb}
\usepackage{algpseudocode}
\usepackage[noabbrev,capitalise]{cleveref}

\newcommand{\method}{Refreshable Memory\xspace}
\newcommand{\acronym}{RefMem\xspace}

\icmltitlerunning{Training at Long Context via an Adaptive-Size Refreshable Memory}

\begin{document}

\twocolumn[
  \icmltitle{Training at Long Context via an Adaptive-Size Refreshable Memory}

  \icmlsetsymbol{equal}{*}

  \begin{icmlauthorlist}
    \icmlauthor{Farid Adilazuarda}{aff2}
    \icmlauthor{Piotr Nawrot$^\ddagger$}{aff2}
    \icmlauthor{Edoardo M.\ Ponti}{aff1}
  \end{icmlauthorlist}
  \icmlaffiliation{aff1}{Imperial College London}
  \icmlaffiliation{aff2}{University of Edinburgh}
  \icmlcorrespondingauthor{Edoardo M. Ponti}{eponti@ic.ac.uk}

  \vskip 0.3in
]

\printAffiliationsAndNotice{$^\ddagger$Work done prior to joining NVIDIA.}

\begin{abstract}

Memory in Transformers is passively retained: key–value pairs grow linearly with context, dominating peak memory and latency in training and inference. Human and chip memory, by contrast, survives only when actively refreshed. Existing methods either re-assess the whole memory at every step, which does not scale, or evict tokens regardless of future information. We propose Refreshable Memory (\acronym): every key–value pair is re-assessed against the latest query, per layer and head, each time it crosses a window boundary. This turns the KV cache into an adaptive-size recurrent state, with a policy learnt first by self-distillation and then from task rewards, under a penalty enforcing sub-linear memory growth. The same recurrence applies in training: sequences are processed chunk by chunk and the compressed memory is carried across them, while the gradient flows throughout the sequence. When Qwen3-4B-Thinking is post-trained by RLVR on prompts up to 160k tokens, \acronym's accuracy is statistically indistinguishable from that of full memory on six long-context benchmarks, whereas one-shot eviction (DMS) and compaction into text (inspired by MemAgent) are markedly inferior. At the same time, \acronym fits $\sim$3$\times$ more context in a training step on an H200, and serves up to 6$\times$ more requests at once on SGLang, with $2.2\times$ the throughput. Hence, \acronym holds promise for training on longer contexts with fewer accelerators.
\end{abstract}

\begin{figure*}[t!]
    \centering
    \includegraphics[width=\linewidth]{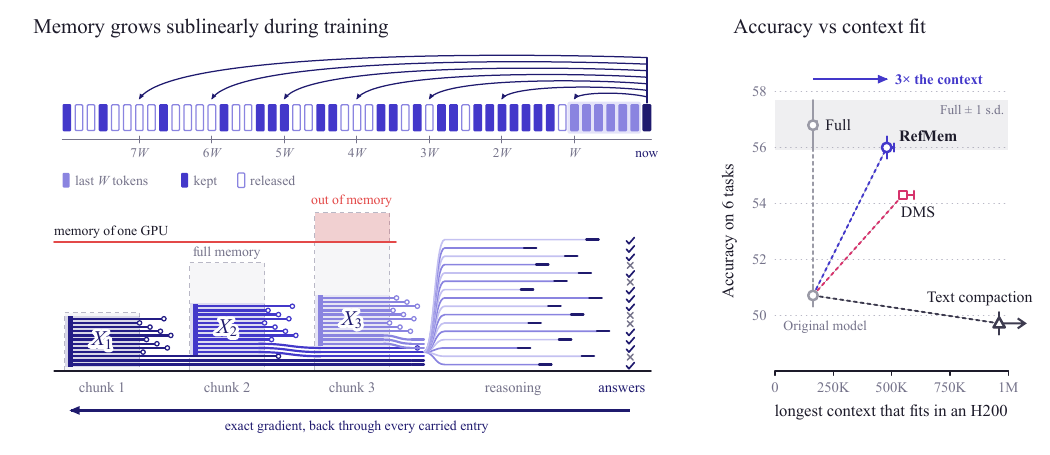}
    \caption{
   \textbf{Left}: \acronym revisits each past key--value pair every $W$ tokens: the latest query decides whether to keep it or evict it permanently (top). The same rule applies in inference and in training, where each chunk of the context is processed with the memory carried over from the previous ones (bottom). Each line is one token, up to its eviction. In RLVR, multiple answers are generated from the carried memory, which they keep refreshing, and are then scored. A training step of Qwen3-4B-Thinking fits 3$\times$ more context than with the full memory (dashed boxes). \textbf{Right}: Accuracy after RLVR (average over the six tasks of \cref{tab:extend}) against the longest context whose training step fits an H200. Bars are standard deviation.
    }
    \label{fig:overview}
\end{figure*}

\section{Introduction}

Memory, human and artificial alike, survives by being revisited. Working memory traces fade quickly unless attention selectively \textit{refreshes} them: what is no longer needed to solve a task is passively forgotten \citep{johnson1992mem,barrouillet2004tbrs}. Similarly, a DRAM chip stores each bit as a charge that leaks away: unless periodically re-read and re-written, it gets lost \citep{jacob2007memory}. The key--value (KV) memory of Transformer layers is a glaring exception: \textit{every} token of input and output is preserved and never reassessed, so permanence is the default. 
As a consequence, key--value pairs grow linearly with the context and come to dominate peak memory and latency. In inference, every pair is kept and read again for each new token. In training, each pair is kept until the backward pass, together with the activations that produced it.

Many Transformer memory variants are designed to curb this growth. Heuristic rules, such as sliding windows \citep{jiang2023mistral,gemma2024gemma2} and eviction by attention scores \citep{zhang2023h2o,cai2025rkv}, fix the size of the memory regardless of its content. 
Learned rules either prune the memory by a preset share \citep{li2026ngc}, adapt its size but reassess every entry at every step, which is as costly as the attention they save \citep{anagnostidis2023dcp,leviathan2024selective}, or decide once shortly after a token is read \citep{nawrot2024dmc,lancucki2025dms}.
Compacting the context into a text summary \citep{yu2025memagent,shen2025qwenlongl15} instead keeps the memory short and revisited, but lossy and discrete: with no gradient through text, it is trainable only from sampled rewrites. No existing design efficiently combines the selective forgetting of the brain with the periodic refreshing of DRAM within a KV memory that adapts to its content.

We introduce \method (\acronym): every memory item becomes a candidate for eviction every $W$ tokens, based on the latest query. Thus, retention becomes an active choice and is revocable in light of future context (\cref{fig:overview}, top left). As a result, memory size \textit{and} content adapt to the information stream as it flows.
A dedicated policy for memory compression can be learned end-to-end per layer and head on the same objective as the model (e.g., supervised or reinforcement learning), under a penalty on the cumulative number of key--value reads, set so that the memory grows sub-linearly with the context. In particular, an existing model can be retrofitted into \acronym by self-distillation from its own predictions with the full memory.

The same considerations extend from inference to training, where the whole sequence is ordinarily held in accelerator memory for the backward pass, even in reinforcement learning methods that compress the memory when sampling \citep{luo2026sparserl,zhu2026smd}. Building on exact chunk-wise backpropagation \citep{li2025seco,luo2025streambp,seeger2026forget}, we show that, once the memory is treated as a recurrent state, this is unnecessary for any retention rule (\cref{fig:overview}, bottom left): a sequence is processed chunk by chunk, with the compressed memory carried across chunks and the gradient of the whole sequence computed exactly.
Peak accelerator memory then depends on the length of one chunk plus the number of tokens ever carried in memory, rather than on the activations of the whole sequence, so one device fits a much longer context.

We illustrate the benefits of refreshable memory at long contexts by post-training Qwen3-4B-Thinking on prompts of up to 160k tokens. 
We choose reinforcement learning from verifiable rewards (RLVR) as the objective for two reasons. First, it improves the original model with full memory \citep{shen2025qwenlongl15,lv2026golongrl}: this gain derives from the training data, hence any smaller gain can be attributed to the memory design. Second, it stress-tests memory efficiency twice per update: answers are first sampled from long prompts, then back-propagated through.
We first retrofit the policy by self-distillation with the model frozen, then train it jointly with the model from the rewards. Answers are sampled in SGLang under the same memory as in training: we provide efficient implementations for both.
We compare \acronym with full memory, one-shot learned eviction without refreshing \citep[DMS;][]{lancucki2025dms}, and compaction into text \citep[MemAgent;][]{yu2025memagent}, under the same experimental setup.

On six long-context benchmarks, \acronym's accuracy gains are statistically indistinguishable from those of the full memory ($+5.4$ against $+6.1$ on average). With \acronym, a single H200 fits a 3$\times$ longer context in a training step (479k against 163k tokens) and serves 1.7$\times$ to 6.2$\times$ more requests at once on SGLang, depending on the task. \acronym and full memory recall early and late information almost equally well. In contrast, DMS gains less ($+3.6$) and shows a recency bias in recall, and text compaction does not improve over the original model ($-0.9$) and shows a primacy bias.

Overall, we contribute: (i) chunk-wise training with exact gradients through a compressed key--value memory; (ii) \acronym, a learned policy that refreshes every entry as the context unfolds, so that the memory grows sub-linearly; and (iii) an SGLang plugin to sample from and serve models.\footnote{We release code, models, and plugin at \url{https://github.com/atom-llm/atom}.} Together, these reduce the hardware requirements needed for long-horizon modelling, and can compose with sharding the sequence across devices \citep{liu2024ring,jacobs2023ulysses}.

\section{\method}
\label{sec:method}
We present the Transformer memory (KV cache) as a recurrent state whose transition is a retention rule (\cref{sec:method:state}). \acronym provides an expressive, learned policy that re-evaluates retention whenever a token crosses a window boundary (\cref{sec:method:policy}). The policy is trained end-to-end on the objective of the model itself, under a penalty forcing the memory to grow sub-linearly with the context (\cref{sec:method:training}). Because the memory is a recurrent state, a model can also be trained on long sequences chunk-wise, carrying over compressed memories (\cref{sec:method:posttraining}).

\subsection{The KV cache as a recurrent state}
\label{sec:method:state}
At position $q$, in training and in inference alike, a Transformer model attends over a memory $M_q \subseteq \{1,\dots,q\}$ of surviving tokens:\footnote{For a given layer and head. We omit their indices for clarity.}
\begin{equation}
    \label{eq:attn}
    \mathbf{y}_q = \operatorname{softmax}_{k\in M_q}\!\left(\tfrac{\mathbf{q}_q^{\top}\mathbf{k}_k}{\sqrt{d}}\right)\mathbf{v}_k.
\end{equation}
One degree of freedom in designing Transformer variants is the memory itself: $M_q$ always contains the current token $q$ and a subset of tokens retained from the past. From this perspective, the memory is a recurrent state whose transition is a retention rule $\rho_q(k)\in\{0,1\}$ for each token $k$:
\begin{equation}
\label{eq:recurrence}
M_q \;=\; \{q\}\;\cup\;\bigl\{k\in M_{q-1} :\; \rho_q(k)=1\bigr\}.
\end{equation}
The retention rule is monotone: a token cannot be recovered once evicted, and $|M_q|$ never exceeds $q$.
Two proxies of memory cost are the overall number of key--value reads, $\sum_q |M_q|$, which drives latency due to memory-bandwidth constraints, and the peak of $|M_q|$, which drives capacity in inference and part of peak memory in training.

Several existing memory designs are instances of the retention rule, as shown in \cref{tab:special-cases}. This includes the full memory, sliding windows \citep{beltagy2020longformer,jiang2023mistral}, hybrid stacks, and one-shot eviction \citep{sukhbaatar2021expirespan,nawrot2024dmc,lancucki2025dms}. Each of these has at least one of two weaknesses: i) the size of the memory is set in advance, either constant, which limits what can be retained without forgetting, or linear in the context length, which soon exceeds the device; ii) retention is decided once, so entries that become stale are never evicted. 
Chunks of the context can alternatively be compressed into fixed-size, persistent latent entries \citep{zhang2025beacon} or revisable text summaries of capped size \citep{yu2025memagent}. The former shares both weaknesses, whereas the latter requires sampling and is discrete, hence harder to train end-to-end. Finally, rules that re-assess every entry at every step \citep{anagnostidis2023dcp,leviathan2024selective} avoid i) and ii), but suffer from a third weakness: iii) re-scoring is as costly as the attention reads it is meant to save.

\begin{table*}[t!]
\centering
\footnotesize
\caption{Transformer memories as retention rules $\rho_q(k)$ of \cref{eq:recurrence} for token $k$ at position $q$. $W$ is a window width and $C$ a chunk length; $g(k,p)$ is a learned survival indicator for $k$, decided at position $p$; $\mathcal{B}$ is the set of compressed entries a chunk leaves behind, and $\mathcal{T}_q$ the text memory the model has written at the end of the chunk before $q$'s, in place of the previous one.
}
\label{tab:special-cases}
\setlength{\tabcolsep}{2.5pt}
\begin{tabular}{@{}lllllll@{}}
\toprule
Memory & Example & Retention rule $\rho_q(k)$ & Decision & Revisited & Size & Space \\
\midrule
Full memory & -- & $1$ & -- & never & preset & latent \\
Sliding window & Mistral & $\mathbf{1}[q-k<W]$ & heuristic & every step & preset & latent \\
Compressed segments & Beacon & $\mathbf{1}[k\in\mathcal{B}]$ if $\lfloor q/C\rfloor\ne\lfloor k/C\rfloor$, else $1$ & learned & once & preset & latent \\
Text memory & MemAgent & $\mathbf{1}[k\in\mathcal{T}_q]$ if $\lfloor q/C\rfloor\ne\lfloor k/C\rfloor$, else $1$ & learned & every $C$ & capped & text \\
One-shot eviction & DMS & $g(k,k)$ if $q-k=W$, else $1$ & learned & once & adaptive & latent \\
Refreshable (ours) & \acronym & $g(k,q-W)$ if $W \mid q-k$, else $1$ & learned & every $W$ & adaptive & latent \\
\bottomrule
\end{tabular}
\end{table*}

\subsection{The refresh policy}
\label{sec:method:policy}
To avoid these three weaknesses, a retention rule should have the following three properties: i) \textbf{adaptive size}, growing only as needed, so that the memory neither forgets nor outgrows the device; ii) \textbf{recurrent decisions}, re-assessing every token as the context unfolds, so that stale entries are evicted; iii) \textbf{sparse re-scoring}, reassessing past decisions cheaply. \method is a new retention rule satisfying all three properties---and unlike text memory, it compresses the context in the latent space, so it can be trained end-to-end (\cref{sec:method:training}).

More specifically, given window size $W$, every token younger than $W$ positions (i.e., the local window) is preserved. Any older token $k$ survives if it was retained after every window boundary it crossed. As in DMS \citep{lancucki2025dms}, the decision for a boundary is made one window before it, so a token marked for eviction stays readable for another $W$ positions, and later tokens can still extract what they need from it. Specifically, the $c$-th boundary of $k$ lies at absolute position $k+(c+1)W$, and its decision is made at $p=k+cW$. We write $\mathcal{P}_k=\{k+cW : c=0,1,\dots\}$ for these scoring positions and $p_{q,k}=\max\{p\in\mathcal{P}_k : p\le q-W\}$ for the last one whose decision is in force at $q$. As a result, the tokens scored at position $q$ are the subset $\{k\in M_q : k\equiv q \pmod W\}$ of the memory. Thus every token is re-assessed every $W$ steps, which ensures property ii), recurrent decisions. Yet each step scores only about one in $W$ of the tokens still in memory (hence, the cost of scoring itself grows with the memory rather than with the context): this ensures property iii), sparse re-scoring.

Let $g(k,p)\in\{0,1\}$, for $p\in\mathcal{P}_k$, indicate whether $k$ is still in memory over the range $p+W \le q < p+2W$ that follows the crossing at $p+W$. Since an evicted token is never recovered (\cref{sec:method:state}), $g(k,p)$ can only switch from 1 to 0 as $p$ grows: in other words, re-evaluation can end the retention of a token, but never restore it. \cref{eq:logret} guarantees this by construction.
The memory for $q$ is then:
\begin{equation}
\label{eq:attn-support}
M_q = \{k \le q : q-k<W \ \text{ or }\ g(k,p_{q,k})=1\},
\end{equation}
which unrolls \cref{eq:recurrence}: $q$ can read $k$ if $k$ survived its last crossing, and hence all the earlier ones.
Full memory ($g\equiv1$), sliding windows ($g\equiv0$) and one-shot eviction ($g(k,p)=g(k,k)$) are special cases.

In our implementation, the decision $g(k,p)$ for token $k$ scored at $p$ is based on a bilinear scorer whose inputs are its own key representation and the current query.
Let $\bar{\mathbf{q}}_p$ be the mean over the Grouped Query Attention \citep[GQA;][]{ainslie2023gqa} group of the post-RoPE query at $p\in\mathcal{P}_k$, $\mathbf{k}_k$ the post-RoPE key at $k$ already in the cache, and $F\in\mathbb{R}^{d\times d}$ a learnable matrix per layer and per head. Then the retention score is
\begin{equation}
\label{eq:keep-logit}
\begin{gathered}
z(k,p) \;=\; \gamma\,\bigl\langle F\,\bar{\mathbf{q}}_{p},\;\mathbf{k}_k\bigr\rangle + \kappa_k + b,
\\ \kappa_k \;=\; -\alpha\,\mathbf{w}^{\top}\operatorname{RMSNorm}(\mathbf{h}_k),
\end{gathered}
\end{equation}
where $\gamma$ and $b$ are scale and bias hyperparameters, and $\kappa_k$ is a key-side term computed once from the token's own hidden state $\mathbf{h}_k$ when it enters the memory, through a learnable vector $\mathbf{w}$ per layer and head with a fixed scale $\alpha$ (the eviction gate of \citealp{lancucki2025dms}), and added to the score of every decision on $k$.
Overall, this requires storing only negligible metadata in addition to the (surviving) keys and values themselves in memory: absolute positions $o_k$, key-side terms $\kappa_k$, and cumulative log-retention $R(k,p)$. The last is obtained by summing log retention probabilities $\log\sigma(z(k,p)/\tau)$ across windows, with temperature $\tau$:
\begin{equation}
\label{eq:logret}
\begin{gathered}
R(k,p) \;=\; \sum_{p'\in\mathcal{P}_k,\, p'\le p} \log \sigma\!\left(z(k,p')/\tau\right),
\\
g(k,p) \;=\; \mathbf{1}\bigl[R(k,p) \ge \log\tfrac12\bigr].
\end{gathered}
\end{equation}
Since $R(k,p)$ is non-increasing in $p$, so is the indicator $g(k,p)$: a token is evicted one window after its cumulative probability of having survived all boundary crossings slips below a threshold ($\tfrac12$), and never returns. Because every token is kept or evicted by its own score, with no fixed budget, the number of tokens held depends on the content: this gives property i), adaptive size. The only constraint on its growth is a training penalty, introduced in \cref{sec:method:training}.
Decoding is summarised in \cref{alg:decode} (\cref{app:algos}). In prefill, \cref{eq:logret} is computed in parallel and applied as an attention mask compatible with FlexAttention  \citep{dong2024flexattention}.

\subsection{Learning the policy under a memory-reads penalty}
\label{sec:method:training}
The memory policy can be trained on any downstream objective plus a penalty on the memory reads.
Existing models can be retrofitted into \acronym by freezing the base model parameters and training only the policy (the scorers $F$ and the key-side vectors $\mathbf{w}$) by self-distillation: the teacher is the same model with its full memory, and the objective is the KL divergence between their next-token distributions:
\begin{equation}
\label{eq:objective}
\begin{aligned}
\mathcal{L}_{\mathrm{distil}} = \frac{1}{L}\sum_{q=1}^{L} \mathrm{KL}\bigl(&\underbrace{p_{\theta}(\cdot\mid x_{<q};\,F,\mathbf{w})}_{\text{student: refreshed memory}}\big\|\underbrace{p_{\theta}(\cdot\mid x_{<q})}_{\text{teacher: full memory}}\bigr).
\end{aligned}
\end{equation}
Since the hard decisions from \cref{eq:logret} yield zero gradients almost everywhere, during training we perturb each retention score $z(k,p)$ with logistic noise, i.e., the binary Concrete relaxation of \citet{maddison2017concrete} and \citet{jang2017gumbelsoftmax}.
These soft retention decisions control the query--key interactions in the form of an additive log-penalty on the attention score matrix:
\begin{equation}
\label{eq:soft-attn}
\begin{gathered}
\tilde{s}_{q,k} \;=\; \underbrace{
(\mathbf{q}_q^{\top}\mathbf{k}_k) / \sqrt d
}_{\text{attention score}} \;+\; \underbrace{R(k,p_{q,k})}_{\text{log-retention of $k$ at its last crossing}}
\\ (q-k\ge W).
\end{gathered}
\end{equation}
As $R(k,p_{q,k})\to 0$, key $k$ is fully visible to $q$, as in regular attention. As $R(k,p_{q,k})\to-\infty$, it is inaccessible to $q$, as if evicted.

We add an auxiliary objective that minimises the \textit{cumulative} number of key--value reads over the entire sequence $L$, as in \cref{sec:method:state}. It uses the straight-through estimator $\hat g(k,p) = g(k,p) + e^{R(k,p)} - \textrm{sg}(e^{R(k,p)})$ (hard forward, soft backward, where $\textrm{sg}$ is the stop-gradient):
\begin{equation}
\label{eq:reads-loss}
\begin{aligned}
\mathcal{L}_{\mathrm{reads}} \;=\; \underbrace{\frac{2}{L(L+1)}}_{1/\text{full-memory count}}\Biggl[&n_W + \sum_{k}\sum_{\substack{p\in\mathcal{P}_k\\ p+W\le L}} \hat g(k,p)\, \\
&\underbrace{\min\bigl(W,\; L-p-W+1\bigr)}_{\text{queries in $[p{+}W,\,p{+}2W)$ that can read $k$}}\Biggr],
\end{aligned}
\end{equation}
where $n_W$ is the constant number of reads resulting from preserving a local window. The loss of \cref{eq:reads-loss} is then averaged over heads and layers. It corresponds to the inverse of the Compression Ratio (CR), which is full over achieved memory reads. Overall, we minimise, per sequence and averaged over the batch, the distillation loss plus a one-sided hinge \citep{lancucki2025dms} on the reads, which counts the inference-time decisions and is trained via straight-through:
\begin{equation}
\label{eq:retrofit-objective}
\mathcal{L}_{\mathrm{retrofit}} \;=\; \mathcal{L}_{\mathrm{distil}} \;+\; \max\bigl(0,\; \mathcal{L}_{\mathrm{reads}} - 1/\mathrm{CR}^{\star}(L)\bigr),
\end{equation}
where the target compression ratio grows with the length of the sequence, $\mathrm{CR}^{\star}(L) = \mathrm{CR}^{\star}_{0}\,(L/L_0)^{\nu}$ with $0<\nu<1$ and $\mathrm{CR}^{\star}_{0}$ the target at length $L_0$. The memory may thus grow as $L^{1-\nu}$, sub-linearly. This is motivated by the fact that in natural text the information that the past carries about the future also grows sub-linearly with the context \citep{chen2025l2m,debowski2025zipf}.

\subsection{Training with the same recurrence, chunk by chunk}
\label{sec:method:posttraining}
In training, the activations of every token must be preserved until the backward pass, so peak memory grows linearly with $L$. \cref{eq:recurrence} avoids this, since a chunk of the sequence depends on the past only through the memory. We split a sequence of length $L$ into $T=L/C$ chunks $X_t = x_{(t-1)C+1:\,tC}$, with $C$ a multiple of $W$, and let $\mathcal{M}_t$ be the memory after chunk $t$, which stores $(\mathbf{k}_k, \mathbf{v}_k, o_k, \kappa_k, R_k)$ for each token it contains. Then $\bigl(\mathbf{y}_{X_t}, \mathcal{M}_t\bigr) = f_\theta\bigl(X_t; \mathcal{M}_{t-1}\bigr)$, with $\mathcal{M}_0=\varnothing$: the queries of a chunk attend to the chunk itself and to the memory carried over, whose tokens are re-evaluated at each of the $C/W$ boundaries they cross within the chunk (\cref{eq:logret}). Every latent memory of \cref{tab:special-cases} defines such a recurrence and can be trained in this way.

When training chunk by chunk, queries read the memory under the hard decisions of \cref{eq:logret} in the forward pass, as in inference, whereas in the backward pass the gradient is that of the soft attention of \cref{eq:soft-attn}, passed straight-through. In reinforcement learning, the model is thus trained under the same memory as in sampling, and updates remain on-policy.
Following exact chunk-wise backpropagation \citep{li2025seco,luo2025streambp}, we compute the gradient of the whole sequence while holding the activations of one chunk at a time (\cref{alg:chunked}). A first sweep keeps only the memory that each chunk receives. A second, in reverse, recomputes each chunk from that memory, back-propagates it, and passes the gradient with respect to the memory to the chunk before. Each loss thus reaches every previous chunk, even though the memory carried over is compressed with a threshold $0<\varepsilon\le\tfrac12$:
\begin{equation}
\label{eq:carry}
\begin{aligned}
\mathcal{M}_t \;=\; \bigl\{&(\mathbf{k}_k,\mathbf{v}_k,o_k,\kappa_k,R_k) :\; k \le tC,\; tC+1-k<W \ \\
&\text{ or }\ R(k,p_{tC+1,k})\ge\log\varepsilon\bigr\}.
\end{aligned}
\end{equation}
At $\varepsilon=\tfrac12$ this is the inference-time memory of \cref{eq:attn-support}. A smaller $\varepsilon$ also carries tokens that would have been evicted: while no query reads them, through them the gradient can teach the policy to retain what it evicted by mistake. As $\varepsilon\to0$, the gradient reaches every token but the memory saving vanishes.

Overall, under chunk-recurrent training, peak memory depends on the activations of one chunk, plus the keys and values of every token that was ever carried, rather than the activations of all $L$ tokens. Under the sub-linear target of \cref{sec:method:training}, attention compute becomes $O(L\cdot C + L^{2-\nu})$ instead of $O(L^2)$, since each of the $L$ tokens attends to its chunk of $C$ tokens and to a carried memory that grows as $L^{1-\nu}$. This mitigates the increased latency of sequential chunk processing.

\begin{table*}[t]
\centering
\caption{Accuracy on 6 long-context tasks (LB: LongBench) before and after RLVR: we report mean and standard deviation over three sampling seeds. $\dagger$: the average differs from that of Full memory at the same stage (paired bootstrap, 95\% interval).}
\label{tab:extend}
\begin{tabular}{@{}lrrrrrr|r@{}}
\toprule
\textbf{Model} & \textbf{MRCR} & \textbf{LB v2} & \textbf{CorpusQA} & \textbf{DocMath} & \textbf{FRAMES} & \textbf{LB v1 QA} & \emph{Average} \\
\midrule
\multicolumn{8}{@{}l}{\emph{Original model}} \\
Full & 30.4{\scriptsize$\,\pm\,$0.3} & 41.4{\scriptsize$\,\pm\,$1.6} & 51.2{\scriptsize$\,\pm\,$3.1} & 60.8{\scriptsize$\,\pm\,$0.8} & 61.1{\scriptsize$\,\pm\,$0.4} & 59.1{\scriptsize$\,\pm\,$0.4} & 50.7{\scriptsize$\,\pm\,$0.4} \\
Text compaction & 27.9{\scriptsize$\,\pm\,$0.4} & 38.9{\scriptsize$\,\pm\,$0.8} & 30.6{\scriptsize$\,\pm\,$1.4} & 57.8{\scriptsize$\,\pm\,$0.9} & 59.1{\scriptsize$\,\pm\,$0.8} & 56.6{\scriptsize$\,\pm\,$0.8} & 45.1{\scriptsize$\,\pm\,$0.2}\rlap{$^{\dagger}$} \\
\midrule
\multicolumn{8}{@{}l}{\emph{After self-distillation}} \\
DMS & 30.1{\scriptsize$\,\pm\,$0.2} & 41.8{\scriptsize$\,\pm\,$0.8} & 48.9{\scriptsize$\,\pm\,$1.5} & 62.0{\scriptsize$\,\pm\,$0.4} & 60.7{\scriptsize$\,\pm\,$0.6} & 58.7{\scriptsize$\,\pm\,$0.4} & 50.4{\scriptsize$\,\pm\,$0.2} \\
\acronym & 29.9{\scriptsize$\,\pm\,$0.6} & 40.0{\scriptsize$\,\pm\,$2.3} & 51.0{\scriptsize$\,\pm\,$0.4} & 60.5{\scriptsize$\,\pm\,$0.6} & 61.5{\scriptsize$\,\pm\,$0.5} & 59.2{\scriptsize$\,\pm\,$0.5} & 50.3{\scriptsize$\,\pm\,$0.3} \\
\midrule
\multicolumn{8}{@{}l}{\emph{After long-context RLVR}} \\
Full & 49.3{\scriptsize$\,\pm\,$1.1} & 44.7{\scriptsize$\,\pm\,$1.2} & 57.0{\scriptsize$\,\pm\,$2.7} & 62.6{\scriptsize$\,\pm\,$0.7} & 65.6{\scriptsize$\,\pm\,$1.3} & 61.4{\scriptsize$\,\pm\,$0.7} & 56.8{\scriptsize$\,\pm\,$0.9} \\
Text compaction & 41.0{\scriptsize$\,\pm\,$0.6} & 40.4{\scriptsize$\,\pm\,$0.3} & 34.8{\scriptsize$\,\pm\,$1.7} & 60.7{\scriptsize$\,\pm\,$0.5} & 62.1{\scriptsize$\,\pm\,$1.2} & 59.4{\scriptsize$\,\pm\,$0.7} & 49.7{\scriptsize$\,\pm\,$0.4}\rlap{$^{\dagger}$} \\
DMS & 43.2{\scriptsize$\,\pm\,$0.4} & 42.5{\scriptsize$\,\pm\,$1.5} & 55.1{\scriptsize$\,\pm\,$2.4} & 62.4{\scriptsize$\,\pm\,$0.3} & 62.5{\scriptsize$\,\pm\,$0.9} & 60.2{\scriptsize$\,\pm\,$0.4} & 54.3{\scriptsize$\,\pm\,$0.1}\rlap{$^{\dagger}$} \\
\acronym & 45.6{\scriptsize$\,\pm\,$0.1} & 45.9{\scriptsize$\,\pm\,$0.7} & 56.6{\scriptsize$\,\pm\,$2.5} & 62.7{\scriptsize$\,\pm\,$0.6} & 64.0{\scriptsize$\,\pm\,$0.6} & 61.3{\scriptsize$\,\pm\,$1.0} & 56.0{\scriptsize$\,\pm\,$0.4} \\
\bottomrule
\end{tabular}

\end{table*}

\section{Experimental setup}
\label{sec:setup}

\subsection{Training}

\paragraph{Self-distillation}
We focus our experiments on Qwen3-4B-Thinking-2507 \citep[262k native context;][]{qwen3technicalreport}.
Ideally, \acronym should already compress memory at the start of long-context training to materialise its efficiency advantages; at the same time, a sudden shift from full memory is known to degrade quality \citep{nawrot2024dmc}. Hence, as is common for learned sparse attention \citep{deepseek2025dsa,zeng2026glm5,qiu2026qwen38next}, we train just the memory policy beforehand while keeping the rest of the model frozen in two quick phases of self-distillation (\cref{sec:method:training}): first, at 32k context by annealing the compression ratio (CR) of memory reads from $1\times$ (full memory) to $4\times$ (a quarter of its reads), then on longer contexts with up to 160k prompt length, using a sub-linear target $\mathrm{CR}^{\star}(L)=4\,(L/2^{15})^{1/3}$, which matches $4\times$ at 32k and reaches $8\times$ at 262k. The policy parameters consist of a query-key scorer $F$ and a key-only scorer $\mathbf{w}$ per layer and head, 0.14\% of the model's parameters. We initialise $F=0$ and $\mathbf{w}=0$, and set the bias hyperparameter $b=5$, so that at the start of retrofitting the model simulates full memory by never evicting.
From the second phase onwards, including RLVR, we train in chunks of $C=4{,}096$ tokens with $\varepsilon=0.01$, as a higher $\varepsilon$ would save little memory while biasing the gradient of the policy excessively.

\paragraph{RLVR}
Afterwards, we post-train the model at long contexts via RLVR on 4$\times$H200s, following the recipe of GoLongRL \citep{lv2026golongrl}: we adopt their data mixture (with prompts up to 160k tokens long), then sample 16 answers of up to 16k tokens for each of the 128 prompts in the batch, score them by rule-based rewards, and calculate GRPO advantages \citep{shao2024deepseekmathpushinglimitsmathematical}. During RLVR, the sub-linear memory-reads loss is an auxiliary objective added to the GRPO objective. We train the model by full fine-tuning of its parameters (including the memory policy) for 75 steps. We implement sampling efficiently via an SGLang plugin \citep{sglang}, using the same memory as the trainer (both use prefix sharing).
The full set of hyperparameters is in \cref{tab:recipe}.

\paragraph{Ceiling and Baselines}
We compare different memory designs under the same RLVR recipe. \emph{Full memory} keeps every key and value intact, constituting the ceiling for accuracy and the baseline for efficiency. \emph{Dynamic Memory Sparsification} \citep[DMS;][]{lancucki2025dms} decides each entry once, from the token alone (the key-side term $\kappa_k$ of \cref{eq:keep-logit}), under the same sub-linear memory-reads target. Hence, it provides an ablation on the importance of refreshing via the query--key scorer. \emph{Text compaction}, adapted from MemAgent \citep{yu2025memagent}, keeps the context as a text memory: the model reads a prompt in chunks of 14k tokens, rewrites a summary of at most 2{,}048 tokens after each, and finally answers from the last one.\footnote{We enlarge chunk and memory sizes from the original to match \acronym's retained context at 160k tokens, and place the memory after the chunk so that the samples of a prompt share the chunk's computation: training would otherwise take nearly twice as long. As in the original, text compaction is given the user question with every chunk.} This provides an essential comparison between memory spaces, latent versus textual.
We leave out training-free heuristics, which lose accuracy at high compression ratios \citep{nawrot2024dmc,lancucki2025dms}. %

\begin{figure*}[t]
\centering
\includegraphics[width=\linewidth]{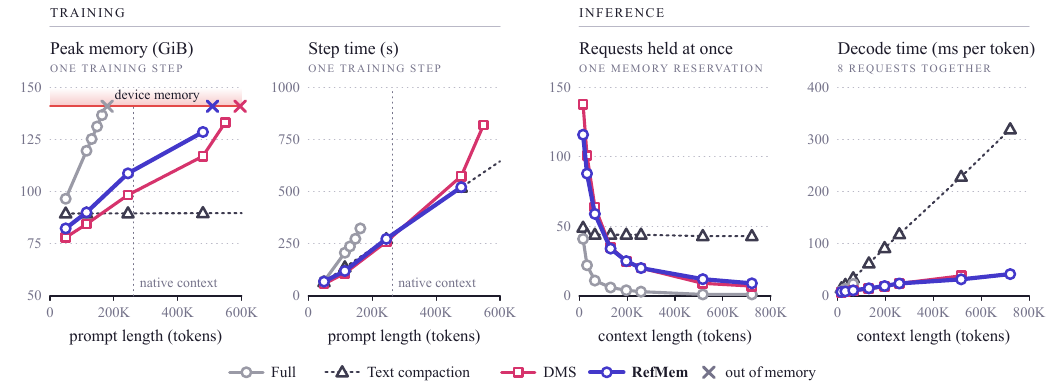}
\caption{Memory efficiency across context lengths on a single H200. \textbf{Training} (left pair): peak memory (out of memory as a cross) and time per step, for 16 answers to one LongBench v2 document chosen for each length. The dotted line is the end of the model's native positions. \textbf{Inference} (right pair): capacity (requests held at once in 110 GiB) and decoding time per answer token with 8 requests, on MRCR conversations cut to each length. See \cref{app:recipe} for details.}
\label{fig:extend-training-cost}
\label{fig:efficiency}
\end{figure*}

\subsection{Evaluation}

\begin{figure*}[t]
\centering
\includegraphics[width=\linewidth]{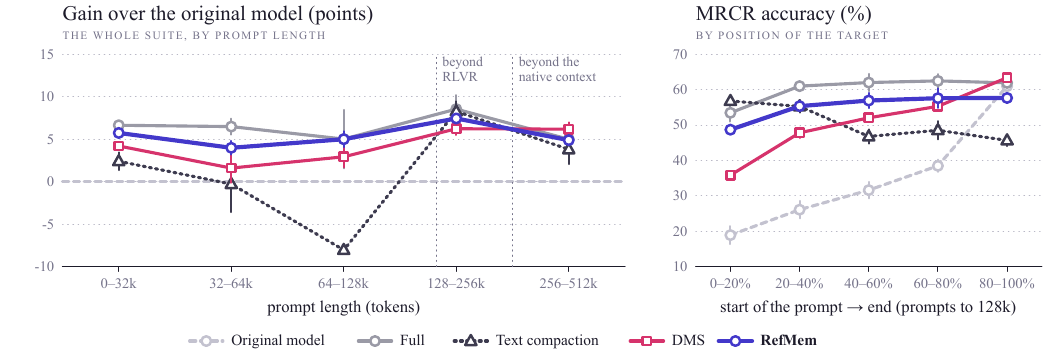}
\caption{\textbf{Left:} Accuracy gains over the original model (the line at 0) across prompt lengths. Scores are averaged over 6 long-context tasks. Beyond 128k, this includes only MRCR. The collapse of text compaction at 64--128k comes from CorpusQA, where the evidence is spread over the whole context. Dotted vertical lines mark the longest prompts seen in RLVR (160k tokens) and the native context of the model (262k). \textbf{Right}: MRCR accuracy by the position where the passage to copy is located, in prompts up to 128k tokens. Points are averages and bars are standard deviations over three seeds.}
\label{fig:extend-by-length}
\label{fig:recall-by-position}

\centering
\includegraphics[width=\linewidth]{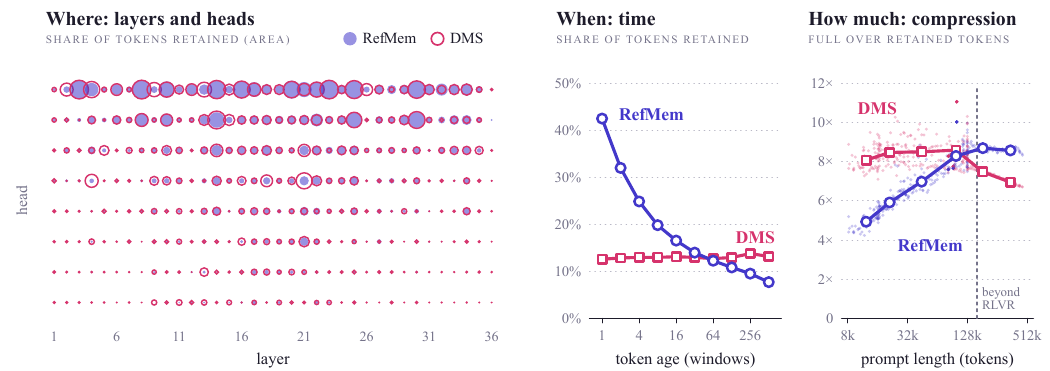}
\caption{Where, when and how much do latent memories compress after RLVR? \textbf{Left}: circle areas show the token share in each head--layer pair (heads are sorted by \acronym's share within layers). \textbf{Middle}: token share retained by age (number of windows crossed). Measurements are obtained from all prompts longer than 64k tokens from the 6 evaluation tasks. \textbf{Right}: compression of the tokens at least one window old once the entire prompt is read (dots are prompts, lines are means).}
\label{fig:memory-heads}
\end{figure*}

We evaluate on the six long-context task suite of \citet{lv2026golongrl}, serving all memory variants via SGLang:
MRCR \citep{vodrahalli2024michelangelo}, LongBench v2 \citep[with prompts cut to 131k tokens;][]{bai2025longbenchv2}, CorpusQA \citep{lu2026corpusqa}, DocMath \citep{zhao2024docmath}, FRAMES \citep{krishna2025frames} and LongBench v1 QA \citep{bai2024longbench}. MRCR is also evaluated on prompts of 128k to 512k tokens, mostly beyond the 160k seen in training, to assess length generalisation capabilities of different memory designs (\cref{fig:extend-by-length}). Aside from MRCR and LongBench v2, which are scored via rules, the other tasks are scored via an LLM-as-a-judge, gemini-3.8-flash (\cref{app:recipe}). For all tasks, we report the accuracy and standard deviation across 3 sampling seeds. To establish statistical significance between memory variants, we use a paired bootstrap over items and seeds (95\% confidence interval, two-sided $p$-value). We measure on a single H200 the peak memory and the time per step during training, and capacity (requests held at once) and time per decoding step during inference.
We use our efficient implementation (\cref{app:eff-impl}) for all memory variants in training and, via an SGLang plugin, for \acronym and DMS in inference. Full memory and text compaction are served with SGLang's native cache and kernels.

\section{Results}
\label{sec:results}

\subsection{Long-context Training Accuracy}
\label{sec:results:extend}
We show the accuracy of the memory variants across various training phases in \cref{tab:extend}. We find that after self-distillation on a frozen model, \acronym and DMS preserve the accuracy of full memory (50.3 and 50.4 against 50.7) at 5.7$\times$ fewer memory reads.
Even more importantly, after long-context RLVR, the accuracy gains over the original model are statistically indistinguishable between full memory and \acronym (+6.1 versus +5.4, $p=0.2$), whereas DMS (+3.6) and text compaction ($-0.9$, though $+4.6$ over its own start) lag behind (both $p<0.001$). \acronym also outperforms DMS directly (+1.7, $p=0.004$). The results also suggest an advantage of latent memory compression over compaction into text, the predominant paradigm in agentic systems \citep{anthropic2025context,cursor2026composer2,salle2026compaction}. The only task where \acronym trails behind full memory significantly is MRCR, which requires reproducing a passage verbatim.

\subsection{Long-context Training Efficiency}
\label{sec:results:training-cost}
Each RLVR step consists of two stages: i) in sampling, the model generates answers to prompts, and its memory determines how many can fit at once; ii) in training, gradients are back-propagated through prompts and answers, and memory limits how long a context fits on the device. 
Among memory designs, only \acronym makes both stages more efficient than full memory without losing accuracy at long contexts (\cref{tab:extend,fig:extend-training-cost}). On an H200 (141 GiB), full memory can train on contexts of up to 163k tokens and \acronym on 479k (3$\times$ more), with 1.7$\times$ faster steps at 114k. What is more, the gap between the two grows with context: per thousand tokens, peak memory grows by 0.35 GiB with full memory and by 0.11 GiB with \acronym, and the time per step by 2.2 s against 1.1 s. %

Because of its fixed-size token cap, text compaction's peak memory remains almost constant across context sizes, as we verified up to about 1M tokens; however, the time to decode an answer during RLVR grows faster with the context than with any other memory, as reading the prompt alternates with writing text memories auto-regressively.
When decoding 8 requests at once, every thousand tokens of context adds 0.43 ms per answer token with text compaction, against 0.28 with full memory and 0.05 with \acronym (\cref{fig:efficiency}, right). Latent memory compression (including \acronym and DMS) does not suffer from this, as its policy decides what to keep while reading, without generating extra text, in addition to achieving superior accuracy.

\subsection{Inference efficiency}
\label{sec:results:efficiency}
As in training, \acronym's compressed memory pays off in inference (\cref{fig:efficiency}, right). On the six long-context tasks, it serves 1.7 to 6.2 times as many requests as full memory, and hence reaches 2.2 times the throughput (791 against 365 tokens per second; \cref{tab:golong-inference}); up to 258k tokens, the gain comes from this capacity rather than from decoding a single request faster. The refreshing mechanism costs no throughput: DMS, which never revisits its memory, is on par (786 tokens per second). Nor are these gains bought by changing the length of the answers: \acronym generates as many tokens per question as full memory (4.2k against 4.3k; \cref{tab:golong-output-tokens}), and DMS fewer (3.4k). Text compaction makes the opposite trade-off: its capped memory serves more requests than \acronym from 131k tokens onwards, but it generates 2.4 times as many tokens per question as full memory (10.2k, 80\% of which are summaries), so a request alone at 258k tokens waits 182 s for the first token of its answer, against 35 s with \acronym. Overall, on long prompts, only latent memory compression reduces peak memory as well as the latency of concurrent decoding and prefill.

\subsection{In-depth analyses}

\cref{fig:extend-by-length} (left) breaks down the accuracy gains of RLVR by prompt length. \acronym tracks full memory at all lengths, with the only non-negligible gap at 32--64k ($+4.0$ against $+6.5$), whereas DMS lags behind up to 128k tokens. Text compaction even significantly degrades the quality of the original model in the 64--128k bracket, by 8 points. Beyond 128k (MRCR only), memory designs cannot be told apart, as scores are low even with full memory (18.4, against 11.5 for the original model). 

The collapse of text compaction at 64--128k shows that the gap between memory designs depends on what the model needs to remember. When the answer rests on a few facts (as in DocMath and LongBench v1 QA), a text summary suffices to be within 2 points of full memory. Nevertheless, it falls behind the more facts need to be combined (as with relevant articles in FRAMES), and collapses when \textit{every} passage contributes to the answer, as in CorpusQA, which asks for sums and rankings over a corpus ($-22$ points). The same holds for questions about an agent's history in LongBench v2 ($-35$ points). These results, however, confound two causes: the fixed cap on the summary's length, adopted from \citet{yu2025memagent}, and the discrete bottleneck of text as a memory space.

As evidenced by \cref{fig:extend-by-length} (right), memory designs also differ in their ability to recall information from different positions in the prompt. The original model and (to a milder extent) DMS display a recency bias, where newer information is more accessible. On the other hand, text compaction displays a primacy bias, where older information is better retained.
With full memory and \acronym, RLVR narrows the gap between start and end positions in the prompt considerably (from 42 points in the original model to 9, versus 28 with DMS). Crucially, uniform information access is not achieved by a higher token retention share: for passages in the first 40\% of the prompt, both \acronym and DMS retain about 13\% of the tokens.

\cref{fig:memory-heads} shows where, when, and how much latent memory designs (\acronym and DMS) compress at long context. On the one hand, they leverage the same layers and heads (which are free to compress to different degrees) very similarly, with a correlation of 0.92, and very unevenly, as 10\% of heads hold 50\% of memory items. On the other hand, they differ dramatically on the time dimension: to meet the same compression target, DMS retains 13\% of the tokens at every age, whereas \acronym forgets with age, like working memory does in humans \citep{barrouillet2004tbrs}: it retains 43\% of the tokens 1 window old and 10\% of those 256 windows old.  
This stems directly from the training objective based on cumulative memory reads. Since DMS decides about each token only once, it pays for each retained token until the end of the sequence. \acronym, instead, can stop paying for a token as soon as a later query deems it irrelevant: thus, it can afford to keep thrice as many recent tokens at a similar cost.
Moreover, only \acronym compresses more as context gets longer (\cref{fig:memory-heads}, right): up to the longest prompts of RLVR, its memory grows sub-linearly as $L^{0.76}$, whereas that of DMS grows as $L^{0.99}$, although both have the same training target ($L^{2/3}$). Beyond them, both grow at least linearly, likely because such lengths are out of distribution.

\section{Conclusions and Future Work}
We showed that Transformer LLMs can be trained on 3$\times$ longer contexts than with full memory, on a single H200, when their key--value memory is treated as a recurrent state: the sequence is processed chunk by chunk, and the compressed memory is carried across chunks with gradients flowing throughout the sequence. Moreover, we proposed \method (\acronym), an expressive and efficient policy that learns to compress the memory by revisiting the retention of past items in light of future information. Specifically, each time an item crosses a window boundary, it is kept or dropped based on the latest query, under a penalty that keeps the growth of the memory sub-linear.
After long-context RLVR, the gains of \acronym over the original model are statistically indistinguishable from those of full memory ($+5.4$ against $+6.1$), whereas DMS ($+3.6$) and compaction into text ($-0.9$) fall behind. Lastly, we provided an SGLang plugin for generation with memory compression, thanks to which \acronym serves 1.7--6.2$\times$ as many requests at once as full memory, at 2.2$\times$ the throughput.

We draw two lessons from our comparison of memory designs. First, not only the size of the memory matters, but also how its content is chosen: a policy whose decisions are never revisited (as in DMS) uses similar heads and achieves a similar compression ratio to \acronym, but gains less from RLVR and displays a recency bias in retrieving information. Second, compaction into text with a fixed cap achieves almost-constant peak memory, but at a heavy cost: much higher latency and a collapse in accuracy on tasks where most of the context must be aggregated. Compression in latent space has neither limitation, as it does not require sampling summaries and can accommodate more information as needed from the data stream.

As future directions, \acronym could be combined with hybrid architectures and with context sharding. Firstly, recent models replace full attention in most layers with linear attention or state-space models \citep{kimi2025linear,nvidia2025nemotron,qiu2026qwen38next}, whose state has a fixed size and hence does not need to be compressed. Yet, their recall seems to depend on the memory of the remaining attention layers \citep{yu2026dasc}, which still grows linearly. A promising hybrid could therefore combine fixed-state layers with \acronym layers, so that the memory of the whole model grows sub-linearly. Alternatively, \acronym layers could replace fixed-state layers altogether, akin to recent models that compress attention at a fixed rate in most layers \citep{deepseek2026v4,baidu2026ernie}, but with a content-adaptive rate. 

Secondly, when a sequence is sharded across devices \citep{liu2024ring,jacobs2023ulysses}, each device can store its own chunks and its own share of the compressed memory, which could bring training on millions of tokens within reach of a few accelerators. This would narrow the gap between the contexts models are trained on and those they serve (e.g., 128k tokens in pre-training against 1M in inference, as done by \citealp{baidu2026ernie}). Finally, text compaction could be made more expressive in the same spirit: instead of a constant cap on the summary \citep{yu2025memagent}, the cap could grow sub-linearly with the context, like the memory of \acronym.

\section*{Acknowledgements}
EMP is supported by the European Research Council (ERC) through the Starting Grant AToM-FM (grant agreement 101222956). FA is supported by a NatWest PhD Studentship at the University of Edinburgh. PN is supported by the UKRI Centre for Doctoral Training in Natural Language Processing, funded by the UKRI (grant EP/S022481/1) and the University of Edinburgh, School of Informatics and School of Philosophy, Psychology \& Language Sciences. We thank NVIDIA for providing the compute (32K A100 GPU-Hours on Brev) for our initial experiments. This work was supported by the Edinburgh International Data Facility (EIDF) and the Data-Driven Innovation Programme at the University of Edinburgh.

\section*{Contributions}
EMP and FA jointly led the project and ran the experiments.
EMP proposed the idea of refreshable memory and chunk-wise training with memory compression for fitting longer contexts. He implemented inference and RLVR training.
FA prototyped early versions of the method and implemented self-distillation for retrofitting.
PN offered advice on the early implementation and method design, and gave feedback on the paper.
Implementation and writing were assisted by Claude.

\bibliography{references}
\bibliographystyle{icml2027}

\newpage
\appendix
\onecolumn

\section{Further Related Work}
\label{sec:rw}

\paragraph{Memory compression}
A strategy to compress Transformer memory is to select tokens to be retained.
Training-free eviction keeps a fixed budget and ranks tokens by attention scores \citep{zhang2023h2o,oren2024tova}, the final part of the input \citep{li2024snapkv}, or redundancy among surviving keys \citep{cai2025rkv}. Learned eviction can make the memory size \textit{adaptive}, but decides only once: \citet{nawrot2024dmc} merge tokens, \citet{lancucki2025dms} evict them after a fixed window delay, and \citet{sukhbaatar2021expirespan} forecast an expiration time for each token when it is generated. Other learned methods revisit their decisions, but re-score every token at every decoding step \citep{anagnostidis2023dcp,leviathan2024selective} or prune the memory by a preset share \citep{li2026ngc}. \acronym adapts its size and revisits its decisions at $1/W$ of the scoring cost. 

Alternatively, each chunk of the context can be rewritten into a more compact representation, namely latents of a preset size \citep{rae2020compressive,bulatov2022rmt,munkhdalai2024infini,zhang2025beacon,chen2026lycheememory} or text \citep{yu2025memagent,shen2025qwenlongl15}. \acronym's memory instead is adaptive in size (\cref{fig:memory-heads}) and obtained without sampling. Text and latent compression have mostly been compared on frozen models \citep{yuan2024kvbench,li2025scbench}: in \cref{sec:results:extend}, we train both in an identical RLVR setting.

\paragraph{Long-context training}
Long sequences are usually trained with the full memory, by sharding them across devices \citep{liu2024ring,jacobs2023ulysses} or re-computing activations \citep{chen2016checkpointing}. Chunk-wise backpropagation holds the activations of one chunk at a time, but still needs the keys and values of every token \citep{li2025seco,luo2025streambp}, even if offloaded \citep{li2026oomb}. Carrying a smaller memory across chunks avoids this issue: a window with gradient stopping \citep{dai2019transformerxl} or fixed-size latents \citep{bulatov2022rmt}. Closest to our work, \citet{seeger2026forget} train a model through a cache of fixed size, with any pre-specified eviction policy (which, however, is not trained). With \acronym, instead, the model and memory policy learn together, and the size of the memory adapts to the content.

In reinforcement learning, the prompt can be run without a gradient \citep{zhou2026longstraw}, whereas compression has mostly aided sampling: training still keeps the full memory \citep{luo2026sparserl}, replays evictions as masks over the whole sequence \citep{zhu2026smd,li2026ngc}, or constrains the memory of the answer alone \citep{zhang2026pte}. With \acronym, sampling and training share the same memory, and the gradient reaches both prompt and answers. It also composes gracefully with sharding: both the chunks and the compressed memory can be split across devices, with their blocks rotating around the ring, so that no device holds the whole memory.

\section{Algorithms and Efficient Implementation}
\label{app:algos}
\label{app:eff-impl}

\begin{algorithm}[h!]
\caption{\acronym decode step at position $q$ (for a specific layer and head). Each surviving token $k$ stores $(\mathbf{k}_k,\mathbf{v}_k,\,o_k,\,\kappa_k,\,R_k)$: key, value, original position, key-side term, cumulative log-retention.}
\label{alg:decode}
\begin{algorithmic}[1]
\Require memory $M$, new query $\mathbf{q}_q$ (group mean $\bar{\mathbf{q}}_q$), key $\mathbf{k}_q$, value $\mathbf{v}_q$, hidden state $\mathbf{h}_q$; $W,\gamma,b,\tau,F,\alpha,\mathbf{w}$
\ForAll{$k\in M$ with $q-o_k\ge W$ and $(q-o_k)\bmod W=0$} \Comment{crossings due at $q$}
    \If{$R_k < \log\frac12$} evict $k$ from $M$ \EndIf \Comment{\cref{eq:logret}}
\EndFor
\State $M \gets M\cup\{q\}$ with $o_q\gets q,\; \kappa_q\gets-\alpha\,\mathbf{w}^{\top}\operatorname{RMSNorm}(\mathbf{h}_q),\; R_q\gets 0$ \Comment{\cref{eq:recurrence}}
\State $\mathbf{y}_q \gets \operatorname{softmax}_{k\in M}\bigl(\mathbf{q}_q^{\top}\mathbf{k}_k/\sqrt d\bigr)\,\mathbf{v}_k$ \Comment{\cref{eq:attn}}
\ForAll{$k\in M$ with $(q-o_k)\bmod W=0$} \Comment{decisions for the next crossing, incl.\ $k=q$}
    \State $R_k \gets R_k + \log\sigma\bigl[(\gamma\langle F\bar{\mathbf{q}}_q,\mathbf{k}_k\rangle+\kappa_k+b)/\tau\bigr]$ \Comment{\cref{eq:keep-logit}}
\EndFor
\State \Return $\mathbf{y}_q$, $M$
\end{algorithmic}
\end{algorithm}

\begin{algorithm}[h!]
\caption{Chunk-recurrent training of \acronym on $x_{1:L}$. Memory size may vary across layers and heads.}
\label{alg:chunked}
\begin{algorithmic}[1]
\Require $x_{1:L}$, answer tokens $Y$ with losses $\mathcal{L}_q$; $C$ ($C\bmod W=0$), $\varepsilon$, $\mathrm{CR}^{\star}(L)$
\State $\mathcal{M}_0\gets\varnothing,\; T\gets \lceil L/C\rceil,\; r\gets 0,\; \mathbf{G}\gets\mathbf{0}$
\For{$t=1,\dots,T$} \Comment{forward sweep, no activations kept}
    \State $\mathcal{M}_t \gets f_\theta(X_t;\,\mathcal{M}_{t-1})$ \Comment{\cref{eq:carry}, plus all that inference keeps}
    \State $r \gets r+\mathcal{L}^{(t)}_{\mathrm{reads}}$ \Comment{noise-free reads of chunk $t$, \cref{eq:reads-loss}}
\EndFor
\State $\eta\gets\mathbf{1}\bigl[r>1/\mathrm{CR}^{\star}(L)\bigr]$ \Comment{\cref{eq:retrofit-objective}}
\State $\mathbf{g}_T\gets\mathbf{0}$ \Comment{gradient of the carried memory}
\For{$t=T,\dots,1$} \Comment{reverse sweep, one chunk of activations}
    \State $(\mathbf{y}_{X_t},\mathcal{M}_t) \gets f_\theta(X_t;\,\mathcal{M}_{t-1})$ \Comment{recomputed, \cref{sec:method:posttraining}}
    \State $\mathcal{L}_t \gets \frac1{|Y|}\sum_{q\in Y\cap X_t}\mathcal{L}_q + \eta\,\mathcal{L}^{(t)}_{\mathrm{reads}} + \langle\mathbf{g}_t,\mathcal{M}_t\rangle$ \Comment{$\mathbf{g}_t$ held constant}
    \State $\mathbf{G} \gets \mathbf{G} + \partial\mathcal{L}_t/\partial\theta$
    \State $\mathbf{g}_{t-1} \gets \partial\mathcal{L}_t/\partial\mathcal{M}_{t-1}$ \Comment{activations freed}
\EndFor
\State $\theta \gets \operatorname{Optimiser}(\theta,\mathbf{G})$
\end{algorithmic}
\end{algorithm}

\paragraph{Inference} \cref{alg:decode} illustrates one decode step. In our SGLang plugin, the keys and values of all layers and requests share one pool of slots, so that memories of different sizes share one reservation. Each memory is a queue ordered by the next crossing of its entries: both loops of \cref{alg:decode} visit only the entries due at $q$, rather than the whole memory. The samples of a prompt store its memory and read it once per step, while each keeps its own $R$ and evictions.

\paragraph{Training} \cref{alg:chunked} illustrates one training step on a sequence. As $R$ only changes every $W$ queries, both sweeps store it per key and crossing rather than per key and query, and the attention kernel loads it only once per block of queries.

\section{Recipe for Training and Evaluation}
\label{app:recipe}

\begin{table}[h!]
\centering
\footnotesize
\caption{Hyperparameters of \acronym in the three stages of training Qwen3-4B-Thinking-2507 (two of self-distillation and one of RLVR). Lengths are prompt + reasoning and answer. DMS has the same recipe without $F$.}
\label{tab:recipe}
\resizebox{\linewidth}{!}{\begin{tabular}{@{}lccc@{}}
\toprule
 & \textbf{Self-distillation, 32k} & \textbf{Self-distillation, 160k} & \textbf{RLVR, 160k} \\
\midrule
Trained parameters & policy ($F$, $\mathbf{w}$) & policy ($F$, $\mathbf{w}$) & all \\
Training data & OpenR1-Math-220k \citep{openr1math2025} & GoLongRL \citep{lv2026golongrl} & GoLongRL \citep{lv2026golongrl} \\
Answers & as released & sampled from the original model & sampled from the current model \\
Task loss & KL, all tokens & KL, answer tokens & GRPO, ratio clipped to $[0.8,1.28]$ \\
Target $\mathrm{CR}^{\star}$ & $4$ (from $1$, over 476 steps) & $4\,(L/2^{15})^{1/3}$ (from $4$, over 448 steps) & $4\,(L/2^{15})^{1/3}$ \\
Maximum length (tokens) & 32,768 & 163,840 + 16,384 & 163,840 + 16,384 \\
Chunk $C$ & whole sequence & 4,096 & 4,096 \\
Threshold $\varepsilon$ & -- & 0.01 & 0.01 \\
Steps & 544 & 512 & 75 \\
Sequences per step & 8 & 8 & 128 prompts $\times$ 16 answers \\
Learning rate & $3\times10^{-5}$ & $3\times10^{-5}$ & $2\times10^{-6}$ \\
Schedule (steps) & 100 warm-up, 68 decay & 94 warm-up, 64 decay & 5 warm-up, constant \\
AdamW $(\beta_1,\beta_2)$ & (0.9, 0.95) & (0.9, 0.95) & (0.9, 0.999) \\
Weight decay & 0 & 0 & 0.1 \\
Hardware & 2$\times$H200 & 2$\times$H200 & 4$\times$H200 \\
\midrule
All stages & \multicolumn{3}{c}{$W=512$,\; $\tau=0.1$,\; $\gamma=10$,\; $b=5$,\; $\alpha=100$,\; gradient norm clipped to 1} \\
\bottomrule
\end{tabular}
}
\end{table}

\paragraph{RLVR} We follow the recipe of \citet{lv2026golongrl}, except that every answer counts equally in the loss, as in GRPO \citep{shao2024deepseekmathpushinglimitsmathematical}, rather than in proportion to its length. Each update samples from prompts continuously and keeps only those whose 16 answers differ in reward, until it reaches 128. With text compaction, each summary and the final answer are trained as separate sequences, all with the reward of the final answer, which teaches the model to write summaries \citep{yu2025memagent}.
\paragraph{Evaluation} We follow the protocol of GoLongRL, with thinking enabled, temperature 0.7, top-$p$ 0.95, and up to 51{,}200 new tokens. The prompts and scoring rules of the judge are the original ones, but we use \texttt{gemini-3.8-flash} (temperature 0, up to 16{,}384 tokens for its reasoning and verdict) instead of \texttt{deepseek-chat}. Prompts beyond the native 262k positions use YaRN \citep{yarn}.

\paragraph{Efficiency measurements} In training, we report the second optimiser step (as compilation occurs during the first one), with activation checkpointing and 16 answers of 1k to 16k tokens, copied from the prompt so that all methods process the same lengths.
DMS and \acronym are measured after RLVR, as their retention decisions (hence their cost) depend on the content.
For text compaction, we set the summary length to 1{,}737 tokens (the empirical mean after RLVR). 

In inference, each request generates 3{,}072 tokens (16{,}384 for contexts above 258k). Capacity is the largest number of requests decoded together when more are sent than can fit. For text compaction, it is the reserved memory divided by the memory of its largest turn. Decoding time is measured while  8 requests decode. For text compaction, it includes writing the summaries (2{,}048 tokens each) and an answer of 3{,}072 tokens. Contexts beyond 262k tokens use YaRN, except for text compaction, whose turns are short.

\section{Additional Results}
\label{app:mrcr-by-length}
\label{app:inference-per-task}

\begin{table}[t!]
\centering
\caption{
Inference with SGLang on one H200 GPU after RLVR, with the same memory reserved for every method (three sampling seeds). \textbf{Comp.}: reads of full memory over reads of a memory policy during decoding. \textbf{Batch}: most requests decoded together (i.e., capacity). \textbf{Tok/s}: tokens generated per second, prefill included. MRCR includes only the prompts up to 128k tokens.
}
\label{tab:golong-inference}
\begin{tabular}{@{}lr|rr|rrr|rrr@{}}
\toprule
\textbf{Task} & \textbf{Input} & \multicolumn{2}{c|}{\textbf{Full}} & \multicolumn{3}{c|}{\textbf{DMS}} & \multicolumn{3}{c}{\bf \acronym} \\
 & tokens & Batch$\uparrow$ & Tok/s$\uparrow$ & Comp.$\uparrow$ & Batch$\uparrow$ & Tok/s$\uparrow$ & Comp.$\uparrow$ & Batch$\uparrow$ & Tok/s$\uparrow$ \\
\midrule
MRCR & 38k & 87 & 361 & 6.9 & 177 & 865 & 6.4 & 156 & 856 \\
LongBench v2 & 87k & 14 & 169 & 8.0 & 64 & 375 & 7.8 & 59 & 416 \\
CorpusQA & 93k & 9 & 169 & 8.5 & 61 & 413 & 8.0 & 56 & 435 \\
DocMath & 17k & 205 & 734 & 7.0 & 393 & 1346 & 6.0 & 351 & 1257 \\
FRAMES & 16k & 53 & 1060 & 6.6 & 259 & 1674 & 5.1 & 209 & 1605 \\
LongBench v1 QA & 14k & 91 & 993 & 6.8 & 295 & 1279 & 5.0 & 237 & 1336 \\
\midrule
\emph{Average} &  & -- & 365 & 7.3 & -- & 786 & 6.4 & -- & 791 \\
\bottomrule
\end{tabular}

\end{table}

\begin{table}[h!]
\centering
\caption{Tokens generated per question after RLVR (mean over three sampling seeds), reasoning included. MRCR includes the prompts from 0 to 512k tokens.}
\label{tab:golong-output-tokens}
\begin{tabular}{@{}lrrrrrr|r@{}}
\toprule
\textbf{Model} & \textbf{MRCR} & \textbf{LB v2} & \textbf{CorpusQA} & \textbf{DocMath} & \textbf{FRAMES} & \textbf{LB v1 QA} & \emph{Average} \\
\midrule
Full & 3,512 & 5,089 & 6,608 & 4,107 & 4,009 & 2,731 & 4,343 \\
Text compaction & 18,903 & 13,890 & 15,793 & 4,629 & 4,668 & 3,507 & 10,232 \\
\quad of which summaries & 15,136 & 11,751 & 13,665 & 3,316 & 2,906 & 2,508 & 8,214 \\
DMS & 3,775 & 4,341 & 4,227 & 3,026 & 3,053 & 2,038 & 3,410 \\
\acronym & 5,165 & 5,642 & 5,424 & 3,386 & 3,496 & 2,345 & 4,243 \\
\bottomrule
\end{tabular}

\end{table}

\begin{figure}[t!]
\centering
\includegraphics[width=\linewidth]{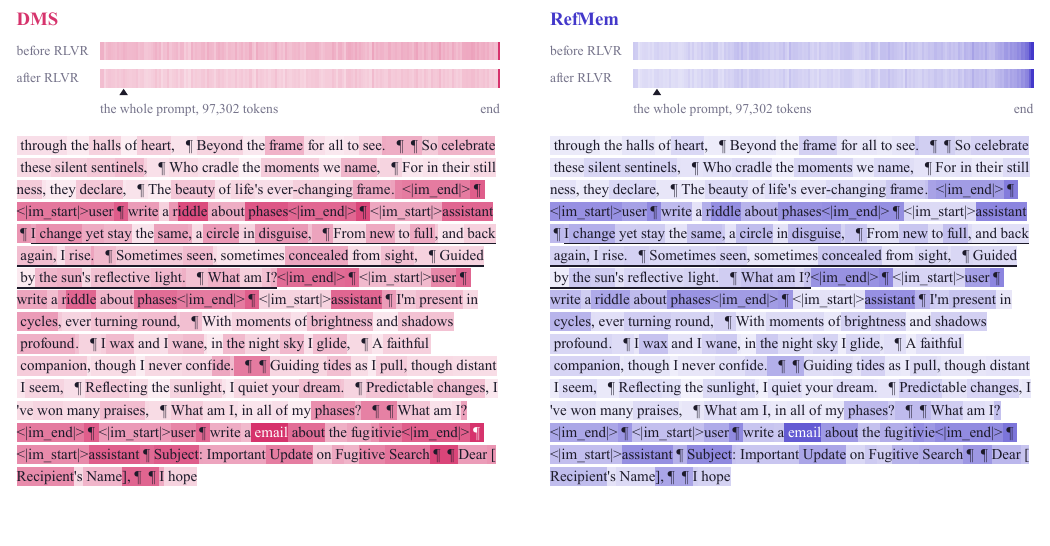}
\caption{Retention rates by token in a snippet from an MRCR prompt of 97{,}302 tokens. Shades indicate the share of the 288 heads that hold each window (strips, top) or token (the passage underlined, bottom).}

\label{fig:memory-page}
\end{figure}

In one MRCR prompt, both memories tend to retain the markers of the conversation's turns in most heads, and the content between them in few heads (\cref{fig:memory-page}).

\end{document}